\documentclass[11pt]{article}
\usepackage{ifthen}
\usepackage{mdwlist}
\usepackage{amsmath,amssymb,amsfonts,amsthm}
\usepackage{bm}
\usepackage[colorlinks=true,linkcolor=blue,citecolor=blue,urlcolor=blue]{hyperref}
\usepackage{enumitem}
\usepackage{graphicx}
\usepackage{xspace}
\usepackage{verbatim}
\usepackage{algorithm}
\usepackage{algpseudocode}
\usepackage[margin=1in]{geometry}
\usepackage{color}
\usepackage{thm-restate}
\usepackage{latexsym}
\usepackage{epsfig}
\usepackage{cleveref}
\usepackage[colorinlistoftodos,textsize=scriptsize]{todonotes}
\def\withcolors{1}
\def\withnotes{1}

\renewcommand{\epsilon}{\ve}
\def\ve{\varepsilon}

\newcommand{\E}{\mbox{\bf E}}

\newcommand{\pr}[2][]{\mathrm{Pr}\ifthenelse{\not\equal{}{#1}}{_{#1}}{}\!\left[#2\right]}

\newtheorem{theorem}{Theorem}

\newtheorem{remark}[theorem]{Remark}

\newtheorem{lemma}[theorem]{Lemma}

\newtheorem{definition}[theorem]{Definition}

\numberwithin{theorem}{section} 
\numberwithin{assumption}{section} 
\numberwithin{nontheorem}{section} 
\numberwithin{proposition}{section} 
\numberwithin{observation}{section} 
\numberwithin{remark}{section} 
\numberwithin{fact}{section} 
\numberwithin{lemma}{section} 
\numberwithin{claim}{section} 
\numberwithin{corollary}{section} 
\numberwithin{case}{section} 
\numberwithin{dfn}{section} 
\numberwithin{definition}{section} 
\numberwithin{question}{section} 
\numberwithin{openquestion}{section} 
\numberwithin{res}{section}

\ifnum\withcolors=1
  \newcommand{\gcolor}[1]{{\color{red}#1}} 
\else

  \newcommand{\gcolor}[1]{{#1}}
\fi

\ifnum\withnotes=1
  \newcommand{\gnote}[1]{\par\gcolor{\textbf{G: }\sf #1}} 
  \newcommand{\gfootnote}[1]{\footnote{{\bf \gcolor{Gautam}}: {#1}}}

\else
  \newcommand{\gnote}[1]{}
  \newcommand{\gfootnote}[1]{}

\fi
\newcommand{\ignore}[1]{\leavevmode\unskip} 

\usepackage{tikz}
\usetikzlibrary{decorations.pathreplacing}
\usepackage{mathtools}
\numberwithin{equation}{section}

\title{Why and When Does Random Reshuffling Beat SGD?}

\author {
Xingtu Liu\thanks{Department of Statistics and Data Science, University of California, Los Angeles. {\tt rltheory@outlook.com}.}
}

\begin{document}
\maketitle

\begin{abstract}
Stochastic gradient descent (SGD) is one of the most fundamental algorithms in machine learning. In practice, its performance depends on how training samples are drawn. Sampling without replacement, also known as random reshuffling (RR), is observed to converge faster than sampling with replacement. However, the theory behind this phenomenon is still not well understood. In this paper, we study why and when RR outperforms SGD by comparing the norms of their expected update operators. A smaller norm implies faster convergence. Using tools from probability and combinatorics, we show that pairwise interactions among samples induce a contraction property behind RR. This property provides an insight into the advantage of RR over SGD. Building on this perspective, we further show that RR's operator norm is at most SGD's for all step sizes $\alpha$ satisfying $0 \leq \alpha \lesssim 1/\sqrt{n}$, thereby settling the optimal step-size scale for the RS–GD inequality in the COLT 2021 open problem \cite{yun2021open}.
\end{abstract}

\section{Introduction}
\label{sec_1}

A fundamental training objective in machine learning is the finite-sum form $f(x)=\frac{1}{n}\sum_{i=1}^n f_i(x)$.  Stochastic gradient descent (SGD) \cite{robbins1951stochastic} is a classical randomized method to minimize this objective. A natural way to perform SGD is to draw samples from the dataset \textit{with replacement}. However, it has been observed \cite{bottou2009curiously,bottou2012stochastic,bengio2012practical} that sampling \textit{without replacement} can lead to faster convergence. This alternative sampling scheme, known as random reshuffling (RR), divides the training procedure into many epochs. At the beginning of each epoch, the sample indices are randomly reshuffled and then visited exactly once in the resulting order. Throughout this paper, we refer to SGD with replacement simply as SGD and SGD without replacement as RR. Although RR is widely used in practice, it has long been regarded as a heuristic. The theoretical foundations of RR remained largely unexplored until the past decade. Under smoothness and (strong) convexity assumptions, RR has been shown to achieve faster convergence rates than SGD \cite{nagaraj2019sgd,haochen2019random,ahn2020sgd,mishchenko2020random,rajput2020closing,safran2020good,gurbuzbalaban2021random,garrigos2023handbook,liu2026random}. A complementary line of work \cite{recht2012beneath,israel2016arithmetic,zhang2018note,lai2020recht,de2020random,yun2021open,liu2025note,peng2026resolution} seeks to understand the advantage of RR over SGD through the lens of noncommutative matrix inequalities. A simple motivating example \cite{recht2012beneath} is the case of two symmetric matrices $A$ and $B$. Sampling with replacement yields four possible products, $A^2, AB, BA$, and $B^2$, each with probability $1/4$, and sampling without replacement yields only $AB$ and $BA$, each with probability $1/2$. The difference between the corresponding expected matrix products has
\begin{align}
\frac{(A+B)^2}{4}-\frac{AB+BA}{2}
=\frac{(A-B)^2}{4}\succeq 0. \label{eqn_1}
\end{align}
This elementary identity shows how sampling without replacement can yield a smaller expected matrix product, and motivates the matrix version of the AM-GM inequality
\begin{align}
    \left\|\frac{1}{n}\sum_{i=1}^{n} A_i\right\|^n
    \overset{?}{\geq}
    \left\|\frac{1}{n!}
    \sum_{\sigma\in\mathcal{S}_n}
    \prod_{i=1}^{n} A_{\sigma(i)}\right\|. \label{eqn_mam}
\end{align}
Here $\mathcal{S}_n$ denotes the set of all possible permutations $\sigma: [n] \rightarrow [n]$, where $[n] = \{1,2,\dots,n\}$ denotes the set of integers from $1$ to $n$. The above inequality holds for $n=2$ and $n=3$ \cite{recht2012beneath,israel2016arithmetic,zhang2018note}. Unfortunately, it fails to hold in general for $n\geq 5$ \cite{lai2020recht,de2020random}. As subsequently observed 
by \cite{yun2021open}, the counterexamples rely on 
rank-deficient PSD matrices, leaving open the possibility 
that the inequality may hold when all matrices have small condition numbers. This observation is 
particularly relevant to stochastic gradient methods, where 
the update matrices are typically close to the identity 
when the step size is small. To see this connection, consider a quadratic finite-sum optimization problem of the form 
$\min_x f(x)=\frac{1}{2n}\sum_{i=1}^n x^\top M_i x$, 
where $0\preceq M_i\preceq I$ for all $i\in[n]$. 
Applying SGD with a constant step size $\alpha$, we obtain
\begin{align}
    \mathbb{E}[x_t]
    = \left(I-\frac{\alpha}{n}\sum_{i=1}^{n} M_i\right)
    \mathbb{E}[x_{t-1}]
    = \left(I-\frac{\alpha}{n}\sum_{i=1}^{n} M_i\right)^t x_0.
    \label{eqn_2}
\end{align}
In contrast, one epoch of RR yields
\begin{align*}
    x_n
    = \left(I-\alpha M_{\sigma(n)}\right)x_{n-1}
    = \left(\prod_{i=0}^{n-1}
    \left(I-\alpha M_{\sigma(n-i)}\right)\right)x_0,
\end{align*}
where $\sigma$ is a uniformly random permutation of $[n]$.
Taking the expectation with respect to $\sigma$, we obtain
\begin{align}
    \mathbb{E}[x_n]
    &= \left(\frac{1}{n!}
    \sum_{\sigma\in\mathcal{S}_n}
    \prod_{i=0}^{n-1}
    \left(I-\alpha M_{\sigma(n-i)}\right)\right)x_0.
    \label{eqn_3}
\end{align}
Setting $t=n$ in \cref{eqn_2} ensures that both methods 
are compared after the same number of gradient evaluations. 
With the update matrices defined as $A_i=I-\alpha M_i$, 
the spectral norms of the expected update operators in 
\cref{eqn_2} and \cref{eqn_3} correspond precisely to the 
two sides of the matrix AM-GM inequality in \cref{eqn_mam}. 
Note that $(1-\alpha)I\preceq A_i\preceq I$ and these matrices are well-conditioned when $\alpha$ 
is small. It was shown in \cite{peng2026resolution} that the matrix AM-GM inequality holds under this setting for step sizes up to order $1/n^2$. However, existing analyses \cite{recht2012beneath,yun2021open,peng2026resolution} rely on extending the intuition behind \cref{eqn_1}, which explains only part of the underlying mechanism that makes RR outperform SGD. We next discuss how these analyses build on the intuition behind \cref{eqn_1} from two perspectives.

\paragraph{Matrix variance} Let $S=\sum_{i=1}^n M_i$, $Q=\sum_{i=1}^n M_i^2$, and 
$\bar{M}=\frac{S}{n}$. To generalize \cref{eqn_1} from two matrices to $n$ matrices, we define the matrix variance as
\begin{align}
    V_M
    := \sum_{i=1}^n(M_i-\bar{M})^2
    = Q-\frac{S^2}{n}
    = \frac{1}{2n}\sum_{i,j=1}^n(M_i-M_j)^2
    \succeq 0.
    \label{eq:matrix_variance}
\end{align}
Let $F = \mathbb{E}_{\sigma} [A_{\sigma(n)}\cdots A_{\sigma(1)}]$ and $G = I-\alpha\bar{M}$. Then \cref{eqn_mam} can be equivalently written as $\|G^n\| \geq \|F \|$. Taking a Taylor expansion of $F$ and $G^n$ with respect to $\alpha$ at zero, we obtain
\begin{align}
    F= I-\alpha S
    +\frac{\alpha^2}{2}(S^2-Q)
    +O(\alpha^3), \quad \text{and} \quad  G^n = I-\alpha S
    +\frac{\alpha^2(n-1)}{2n}S^2
    +O(\alpha^3). \nonumber
\end{align}
Consequently,
\begin{align}
    F-G^n = -\frac{\alpha^2}{2}
    \left(Q-\frac{S^2}{n}\right)+O(\alpha^3) = -\frac{\alpha^2}{2}V_M+ \underbrace{O(\alpha^3)}_{\text{higher-order terms}}.
    \label{eq:variance_correction}
\end{align}
Thus, the matrix variance \(V_M\) captures the leading-order effect of without-replacement sampling. Relative to SGD, RR contributes an additional negative semidefinite term $-\frac{\alpha^2}{2}V_M$ to the expected update. Since $V_M$ measures the heterogeneity among the components, this generalizes the intuition behind \cref{eqn_1} from two matrices to $n$. However, this analysis says little about the structure of the higher-order terms.

\paragraph{Hessian-gradient interaction} The same second-order structure also appears in general smooth objectives through interactions between gradients and Hessians within an epoch \cite{gurbuzbalaban2021random,smith2021origin,beneventano2023trajectories}. For an epoch starting at $x$, let $g_i=\nabla f_i(x)$, $g=\nabla f(x)$, $H_i=\nabla^2 f_i(x)$, and $\bar H=\nabla^2 f(x)$. Assuming locally bounded derivatives through order three, a Taylor expansion for fixed $n$ gives
\begin{align*}
    \mathbb{E}[x_n^{\mathrm{RR}}] = x-\alpha ng+\frac{\alpha^2}{2}\sum_{i\ne j}H_i g_j+O(\alpha^3), \quad \text{and} \quad
    \mathbb{E}[x_n^{\mathrm{SGD}}] = x-\alpha ng+\frac{\alpha^2n(n-1)}{2}\bar H g+O(\alpha^3).
\end{align*}
The products $H_i g_j$ describe how an earlier gradient step changes a later update through the latter's Hessian. Defining the centered Hessian--gradient cross-moment
\[
    C_{Hg}(x)
    :=\frac{1}{n}\sum_{i=1}^n(H_i-\bar H)(g_i-g),
\]
we obtain
\begin{align}
    \mathbb{E}[x_n^{\mathrm{RR}}]
    -\mathbb{E}[x_n^{\mathrm{SGD}}]
    =-\frac{\alpha^2n}{2}C_{Hg}(x)+O(\alpha^3).
    \label{eq:gradient_hessian_interaction}
\end{align}
For the quadratic objective considered before, $g_i=M_i x$ and $H_i=M_i$, so $C_{Hg}(x)=V_M x/n$, and \cref{eq:gradient_hessian_interaction} reduces to \cref{eq:variance_correction} applied to $x$. For general objectives, however, $C_{Hg}(x)$ is a vector whose direction varies with $x$. Unlike $-\frac{\alpha^2}{2}V_M$, the correction $-\frac{\alpha^2 n}{2}C_{Hg}(x)$ need not point in a descent direction.

\paragraph{A shared identity} Both second-order effects above follow from the same identity. Under without-replacement sampling, distinct update positions receive distinct indices. To see this, let $\mathcal{U},\mathcal{W},\mathcal{V}$ be real vector spaces, let $\mathcal{B}:\mathcal{U}\times\mathcal{W}\to\mathcal{V}$ be bilinear, and let $U_1,\dots,U_n\in\mathcal{U}$ and $W_1,\dots,W_n\in\mathcal{W}$ satisfy $\sum_i U_i=0$ and $\sum_i W_i=0$. For $n\ge 2$, a uniformly random permutation $\sigma$, and distinct positions $r\ne s$,
\begin{align}
    \mathbb{E}_{\sigma}\mathcal{B}(U_{\sigma(r)},W_{\sigma(s)}) =\frac{1}{n(n-1)}\sum_{i\ne j}\mathcal{B}(U_i,W_j) =-\frac{1}{n(n-1)}\sum_{i=1}^n\mathcal{B}(U_i,W_i).
    \label{eq:without_replacement_identity}
\end{align}
The first equality holds because $(\sigma(r),\sigma(s))$ is uniformly distributed over ordered pairs of distinct indices. The second holds because the full double sum $\sum_{i,j}\mathcal{B}(U_i,W_j)=\mathcal{B}(\sum_i U_i,\sum_j W_j)$ vanishes. The argument uses only bilinearity, so it applies to noncommuting matrices. With $\mathcal{B}(U,W)=UW$, taking $U_i=W_i=M_i-\bar M$ gives the matrix variance in \cref{eq:variance_correction}, and taking $U_i=H_i-\bar H$ and $W_i=g_i-g$ gives the Hessian–gradient cross-moment in \cref{eq:gradient_hessian_interaction}. Summing over the $\binom{n}{2}$ pairs of positions and multiplying by $\alpha^2$ recovers the corresponding differences between RR and SGD, $-\frac{\alpha^2}{2}V_M$ and $-\frac{\alpha^2 n}{2}C_{Hg}(x)$, respectively.

\paragraph{A new perspective}
The second-order analysis leaves all higher-order terms in the remainder. Since these terms can grow with $n$, they cannot be neglected at larger step sizes. We show that they contain repeated pairwise interactions that further contribute to RR's advantage over SGD. Rather than truncating the expansion by degree, we therefore organize it by the interaction patterns among sample indices.

\section{Why Random Reshuffling Beats SGD}
\label{sec_why}

In this section, we introduce a decomposition of RR's expected update operator that explains why RR can outperform SGD. We first use a sieve method \cite{li2010new} to rewrite $F$ as a signed sum over permutation cycles. Grouping these terms by cycle type then splits $F$ into two parts: a pairing part, consisting of fixed points and pairings, and a remainder involving longer cycles. Lastly, we use Wick's formula \cite{isserlis1918formula,wick1950evaluation} to express the pairing part as a Gaussian expectation, which reveals its contraction property.

\subsection{A Reformulation of $F$}

Recall that the expected matrix product associated with RR is given by $F = \mathbb{E}_{\sigma} [A_{\sigma(1)}\cdots A_{\sigma(n)}]$, where $A_i=I-\alpha M_i$. We denote $X_i=-\alpha M_i$. For the remainder of the paper, we redefine $S=\sum_{i=1}^n X_i$ and $Q=\sum_{i=1}^n X_i^2$. Now we have $F = \mathbb{E}_{\sigma} [(I+X_{\sigma(1)})\cdots(I+X_{\sigma(n)})]$. For $n=2$, averaging the two possible orders gives
\begin{align}
 F =I+X_1+X_2+\frac12(X_1X_2+X_2X_1). \label{F2order}
\end{align}
For general $n$, choosing $k$ brackets gives $k$ distinct labels, with all orderings equally likely. Consequently,
\begin{align}
\label{eq:distinct-expansion}
F=\sum_{k\ge0}\frac1{k!}
 \sum_{\substack{i_1,\ldots,i_k\in[n]\\i_1,\ldots,i_k\text{ pairwise distinct}}}
 X_{i_1}\cdots X_{i_k}.
\end{align}
The term with $k=0$ is $I$, and only $k\le n$ contribute. Note that distinctness here refers only to the indices. Matrices with distinct indices may have identical entries.

As discussed in the previous section, the second-order term $X_1X_2+X_2X_1$ in \cref{F2order} can be rewritten as
\begin{align*}
X_1X_2+X_2X_1 = \sum_{a\neq b} X_a X_b = \sum_{a, b} X_a X_b - \sum_a X_a^2 = S^2 - Q.
\end{align*}
Now we extend this reformulation to arbitrary degrees using the sieve method introduced in \cite{li2010new}. We will show that \begin{equation}\label{eq:signed-sum}
    \sum_{\substack{
        i_1,\ldots,i_k\in[n]\\
        i_1,\ldots,i_k\text{ pairwise distinct}
    }}
    X_{i_1}\cdots X_{i_k}
    =
    \sum_{\tau\in \mathcal S_k}
    \operatorname{sgn}(\tau)\mathcal{A}_\tau
\end{equation}
where $\operatorname{sgn}(\tau)$ denotes the sign of the permutation $\tau$, taking the value $+1$ if $\tau$ is even and $-1$ if $\tau$ is odd, and 
\begin{align*}
    \mathcal{A}_\tau
    =
    \sum_{\substack{
        i_1,\ldots,i_k\in[n]\\
        i_j=i_{\tau(j)}\text{ for every }j
    }}
    X_{i_1}\cdots X_{i_k}.
\end{align*}
In particular, for any permutation $\tau\in\mathcal{S}_k$, its sign is given by
$\operatorname{sgn}(\tau)=(-1)^{k-c(\tau)}$, where $c(\tau)$
denotes the number of cycles in $\tau$, including fixed points. For example, the permutation $\tau=(123)(45)$ consists two cycles and has sign $\operatorname{sgn}(\tau)=-1$. The permutation $\tau=(12)(34)(5)$ consists three cycles and has sign $\operatorname{sgn}(\tau)=1$.
A cycle of $\tau$ requires all positions in that cycle to have a common label. Each cycle chooses its label independently, so different cycles may choose the same value. The matrices are multiplied in the original position order $1,\ldots,k$. 
For example, $\tau=(13)(2)$ imposes $i_1=i_3=a$,
while leaving $i_2=b$ unrestricted. We then have
\begin{align*}
\mathcal{A}_{(13)(2)} =\sum_{a,b}X_aX_bX_a =\sum_a X_aSX_a.
\end{align*}
The singleton cycle $(2)$ is a fixed point.
Summing over its label contributes a factor of $S$ at position 2. We present the following example at degree three. The six permutations give rise to the following terms.
\begin{center}
\renewcommand{\arraystretch}{1.3}
\begin{tabular}{lll}
\hline
Permutation $\tau$
& Required equality
& $\operatorname{sgn}(\tau)\mathcal{A}_\tau$\\
\hline
$(1)(2)(3)$
& Free labels
& $S^3$\\
$(12)(3)$
& $i_1=i_2$
& $-QS$\\
$(13)(2)$
& $i_1=i_3$
& $-\sum_a X_aSX_a$\\
$(23)(1)$
& $i_2=i_3$
& $-SQ$\\
$(123)$
& $i_1=i_2=i_3$
& $+\sum_a X_a^3$\\
$(132)$
& $i_1=i_2=i_3$
& $+\sum_a X_a^3$\\
\hline
\end{tabular}
\end{center}
Combining these terms, we obtain
\begin{align*}
    \sum_{\tau\in \mathcal S_3}
    \operatorname{sgn}(\tau)\mathcal{A}_\tau
    =
    S^3-QS-SQ-\sum_a X_aSX_a
    +2\sum_a X_a^3.
\end{align*}
The general permutation form is $\mathbf{1}_{\{i_1,\ldots,i_k\text{ pairwise distinct}\}}
    =
    \sum_{\tau\in S_k}\operatorname{sgn}(\tau)
    \prod_{j=1}^k
    \mathbf{1}_{\{i_j=i_{\tau(j)}\}}.$
Multiplying both sides by $X_{i_1}\cdots X_{i_k}$ and summing over all labels results in \cref{eq:signed-sum}. 
Substituting \cref{eq:signed-sum} into \cref{eq:distinct-expansion}, we obtain the following reformualtion of $F$,
\begin{align*}
F=\sum_{k\ge0}\frac1{k!}
 \sum_{\tau\in \mathcal S_k}
    \operatorname{sgn}(\tau)\mathcal{A}_\tau.
\end{align*}
The formulation makes the cycle structure underlying each degree of the original expansion explicit. This enables us to group terms that share the same nontrivial cycle pattern across different degrees, which motivates the decomposition developed in the next subsection.

\subsection{A Decomposition of $F$}
\label{sec:decomposition}

Recall that any permutation $\tau\in\mathcal S_k$ can be
decomposed into disjoint cycles. We refer to cycles of length
one as \textit{fixed points}, cycles of length two as \textit{pairings}, and
cycles of length three or more as \textit{long cycles}.
Let $\mathcal D_m$ denote the set of permutations of $[m]$
without fixed points (i.e., derangements), and let
$\mathcal P_m\subseteq\mathcal D_m$ denote the set of
permutations containing only pairings.
In particular, $\mathcal P_m=\emptyset$ when $m$ is odd.
Consequently, $\mathcal D_m\setminus\mathcal P_m$ contains
all derangements with at least one long cycle.
This distinction between pairings and long cycles forms
the basis of our decomposition. We will show that $F$ can be decomposed into the following two part,
\begin{equation}\label{eq:HC}
F=H+C,\qquad H=e^{S}+\sum_{m\ge2}\sum_{\pi\in\mathcal{P}_m}\operatorname{sgn}(\pi)J_\pi,\qquad C=\sum_{m\ge3}\sum_{\pi\in\mathcal{D}_m\setminus\mathcal{P}_m}\operatorname{sgn}(\pi)J_\pi.
\end{equation}
While $\mathcal{A}_\tau$ captures the contribution of a permutation at a fixed degree $k$, $J_{\pi}$ captures the weighted contributions across all degrees from permutations that reduce to $\pi$ upon removing their fixed points. We now proceed to construct $J_\pi$ step by step.

\paragraph{Removing fixed points}
Consider a non-identity permutation $\tau\in\mathcal S_k$.
We remove its fixed points and renumber the remaining positions as $1,\ldots,m$ without changing their relative order. This gives a derangement $\pi\in\mathcal D_m$ with $m\geq 2$. Let $r_j$ be the number of fixed points in the $j$-th gap between these positions, where $r_0$ and $r_m$ count those before the first and after the last position, respectively. Then $k=m+r_0+\cdots+r_m$. The permutation $\tau$ is uniquely determined by $\pi$ and $r=(r_0,\ldots,r_m)$, and conversely, any such pair $(\pi,r)$ defines a permutation $\tau$. Note that removing a fixed point decreases both $k$ and $c(\tau)$ by one. Hence, $\operatorname{sgn}(\tau)=\operatorname{sgn}(\pi) =(-1)^{m-c(\pi)}$. For example, removing the fixed points of $\tau=(24)(1)(3)(5)\in\mathcal S_5$ gives $\pi=(12)$ and $r=(1,1,1)$. In this case, $\mathcal A_\tau=\sum_a SX_aSX_aS$. In general, summing the free labels of the fixed points gives $\mathcal{A}_\tau=W_\pi(r)$, where
\begin{align*}
W_\pi(r)=\sum_{\substack{i_1,\dots,i_m\in[n]\\ i_j=i_{\pi(j)}\text{ for every }j}}S^{r_0}X_{i_1}S^{r_1}X_{i_2}\cdots X_{i_m}S^{r_m}.
\end{align*}
The constraint $i_j=i_{\pi(j)}$ is exactly the constraint of $\tau$ on its surviving positions, and $W_\pi(0)=\mathcal{A}_\pi$.

\begin{definition}\label{def:Jpi}
For $m\ge2$ and $\pi\in\mathcal{D}_m$, the cycle term of $\pi$ is
\begin{equation}\label{eq:Jpi}
J_\pi=\sum_{r_0,\dots,r_m\ge0}\frac{W_\pi(r)}{(m+r_0+\dots+r_m)!}.
\end{equation}
\end{definition}
Thus, $J_\pi$ collects all terms obtained by inserting fixed
points into $\pi$, each weighted by $1/k!$, where $k$ is the
degree of the resulting term. Its contribution to $F$ is
$\operatorname{sgn}(\pi)J_\pi$.
For example, consider $\pi=(12)$, which requires $i_1=i_2$.
With no fixed points, we obtain $Q/2!$.
Inserting one fixed point into any of the three possible gaps
gives the following terms,
\begin{align*}
J_{(12)} =\frac{Q}{2!}
+\frac{SQ+\sum_a X_aSX_a+QS}{3!}+\sum_{r_0+r_1+r_2\geq 2}
\frac{\sum_a S^{r_0}X_aS^{r_1}X_aS^{r_2}}
{(2+r_0+r_1+r_2)!}.
\end{align*}

\paragraph{Integral representation of $J_\pi$}
Define the $m$-dimensional simplex
\begin{align*}
    \Delta_m=\left\{(t_0,\ldots,t_m)\in[0,\infty)^{m+1}:
    \sum_{j=0}^m t_j=1\right\}.
\end{align*}
Since $t_m=1-\sum_{j=0}^{m-1}t_j$, we integrate over the
first $m$ coordinates with $dt=dt_0\cdots dt_{m-1}$.
For nonnegative integers $r_0,\ldots,r_m$, we have the moment formula \cite{olver2010nist}
\begin{equation}\label{eq:moment}
    \int_{\Delta_m}\prod_{j=0}^m\frac{t_j^{r_j}}{r_j!}\,dt
    =\frac{1}{(m+r_0+\cdots+r_m)!}.
\end{equation}
To see this, place $m$ ordered points in $[0,1]$ with
gap lengths $t_0,\ldots,t_m$. Inserting $r_j$ ordered points
into gap $j$ gives a volume of $t_j^{r_j}/r_j!$.
Integrating over $\Delta_m$ gives the volume of
$m+\sum_j r_j$ ordered points in $[0,1]$, which gives \cref{eq:moment}. Taking $r_j=0$ for all $j$
gives $\operatorname{vol}(\Delta_m)=1/m!$. Now we have the following result.

\begin{restatable}{proposition}{propositiona}
\label{prop:integral}
For every $m\ge2$ and $\pi\in\mathcal{D}_m$,
\begin{align*}
J_\pi=\int_{\Delta_m}\sum_{\substack{i_1,\dots,i_m\in[n]\\ i_j=i_{\pi(j)}\text{ for every }j}}e^{t_0S}X_{i_1}e^{t_1S}X_{i_2}\cdots X_{i_m}e^{t_mS}\,dt.
\end{align*}
\end{restatable}

Let $E_j=e^{t_jS}$. For the two three-cycles $(123)$ and $(132)$, and the two pairings $(13)(24)$, we have
\begin{align*}
    J_{(123)}=J_{(132)}=\int_{\Delta_3}
    \sum_a E_0X_aE_1X_aE_2X_aE_3\,dt, \quad J_{(13)(24)} =\int_{\Delta_4}
    \sum_{a,b}E_0X_aE_1X_bE_2X_aE_3X_bE_4\,dt.
\end{align*}
Note that in the last example, $a$ and $b$ are summed
independently and may coincide.
For any $\pi\in\mathcal D_m$, the lowest-degree term of
$J_\pi$ is $\mathcal A_\pi/m!$, obtained by taking the
identity matrix from each exponential. Thus, the
lowest-degree terms in the above examples are $\frac{Q}{2}, \frac{1}{6}\sum_a X_a^3,$ and $\frac{1}{24}\sum_{a,b}X_aX_bX_aX_b$. 
Since $S\preceq 0$, we have $\|E_j\|\leq 1$.
Let $\delta=\max_i\|X_i\|$.
Each cycle of $\pi$ has $n$ possible labels, giving
$n^{c(\pi)}$ index assignments. Together with
$\operatorname{vol}(\Delta_m)=1/m!$, this gives $\|J_\pi\| \leq \frac{n^{c(\pi)}\delta^m}{m!}.$ Having defined $J_\pi$, we can express $F$ as a sum over derangements.

\begin{restatable}{proposition}{propositionb}
\label{prop:cycle-expansion}
Suppose $\delta<1$, which holds for $0\leq\alpha<1$
in the quadratic setting. We have
\begin{equation}\label{eq:cycle-expansion}
    F=e^S+
    \sum_{m\geq 2}\sum_{\pi\in\mathcal D_m}
    \operatorname{sgn}(\pi)J_\pi.
\end{equation}
\end{restatable}

Recall that every derangement in $\mathcal D_m$
either belongs to $\mathcal P_m$ or contains at least
one long cycle. Splitting the sum in
\cref{eq:cycle-expansion} accordingly gives
the decomposition in \cref{eq:HC}. $H$ collects all contributions from fixed points
and pairings, and $C$ contains permutations with at least one long cycle. The signs of the permutations in $\mathcal P_{2r}$
are all $(-1)^r$, so we can also write 
$$H=e^S+ \sum_{r\geq 1}(-1)^r \sum_{\pi\in\mathcal P_{2r}}J_\pi.$$
In particular, the Taylor expansion of $H$ starts with $H=I+S+\frac{1}{2}(S^2-Q)+O(\alpha^3).$
Recall that the expected SGD update is $G^n=(I+S/n)^n$.
To relate our decomposition to the second-order
analysis in Section \ref{sec_1}, we have
\begin{align*}
    H-G^n =-\frac{1}{2}\left(Q-\frac{S^2}{n}\right)
    +O(\alpha^3) =-\frac{\alpha^2}{2}V_M+O(\alpha^3).
\end{align*}
Hence, the second-order difference between RR and SGD
is entirely contained in $H-G^n$.
The difference from the second-order analysis is that
we do not discard the higher-order pairing contributions.
Instead, we collect them in $H$ and separate them from
the contributions involving long cycles.
In the next subsection, we show that $H$ has the following representation
\begin{align*}
    H=\mathbb E_\xi\left[e^{S+\mathrm{i}Z_\xi}\right],
    \qquad
    Z_\xi=\sum_{a=1}^n \xi_a X_a,
\end{align*}
where $\xi_a\overset{\mathrm{i.i.d.}}{\sim}\mathcal N(0,1)$.
This representation allows us to study the contraction
of $H$ without truncating its Taylor expansion.

\subsection{The Contraction Mechanism behind RR}

We now express $H$ in \cref{eq:HC} as the expectation of a Gaussian-perturbed matrix exponential, which gives a norm bound independent of the step size. To obtain this result, we use Wick’s formula (also known as Isserlis’ theorem \cite{isserlis1918formula,wick1950evaluation,janson1997gaussian}). The key observation is that Wick’s formula expresses Gaussian moments as sums over pairings, matching the pairing structure in $H$.

\begin{theorem}[Wick’s formula \cite{isserlis1918formula,wick1950evaluation}]\label{sup:wick}
Let $Y_1,\ldots,Y_m$ be jointly centered real Gaussian random variables with $\Gamma_{ab}=\E[Y_aY_b]$. If $m$ is odd, $\E\prod_{a=1}^mY_a=0$. If $m=2r$, then
\[
    \E\prod_{a=1}^{2r}Y_a=\sum_{\pi\in\mathcal P_{2r}}\prod_{(ab)\in\pi}\Gamma_{ab}.
\]
\end{theorem}

Let $\xi_1,\ldots,\xi_n\overset{\mathrm{i.i.d.}}{\sim}\mathcal N(0,1)$ and define $Z_\xi=\sum_{a=1}^n\xi_a X_a$. By the above theorem, for every collection of indices $i_1,\ldots,i_{2r}$,
\[
    \E_\xi[\xi_{i_1}\cdots\xi_{i_{2r}}]=\sum_{\pi\in\mathcal P_{2r}}\prod_{(ab)\in\pi}\mathbf 1_{\{i_a=i_b\}}.
\]
The Gaussian variables impose the pairing constraints without changing the order of the factors. At degree four, the three pairings give
\[
    \E_\xi[Z_\xi^4]=\sum_{a,b}(X_a^2X_b^2+X_aX_bX_aX_b+X_aX_b^2X_a).
\]
Recall that $E_j=e^{t_jS}$. Applying the Wick’s formula under the integral in Proposition~\ref{prop:integral} gives
\[
    \int_{\Delta_{2r}}\E_\xi[E_0Z_\xi E_1Z_\xi\cdots Z_\xi E_{2r}]\,dt=\sum_{\pi\in\mathcal P_{2r}}J_\pi.
\]
Since $\operatorname{sgn}(\pi)=(-1)^r=i^{2r}$ for $\pi\in\mathcal P_{2r}$, we obtain the following result.

\begin{restatable}{proposition}{propositiongr}
\label{prop:gaussian-representation}
Let $X_1,\ldots,X_n$ be real symmetric matrices with
$S=\sum_{a=1}^nX_a\preceq0$. Let $\xi_1,\ldots,\xi_n$ be independent
standard Gaussian random variables and set
$Z_\xi=\sum_{a=1}^n\xi_aX_a$. Then $H$ defined in \cref{eq:HC} satisfies
\begin{equation}\label{eq:pairing-gaussian-representation}
    H=\E_\xi[e^{S+\mathrm{i}Z_\xi}].
\end{equation}
\end{restatable}

For fixed $\xi$ and $v\in\mathbb C^d$, let $u(t)=e^{t(S+iZ_\xi)}v$. Since $S$ and $Z_\xi$ are real symmetric, $\frac{d}{dt}\|u(t)\|^2=2u(t)^*Su(t)\leq 2\lambda_{\max}(S)\|u(t)\|^2.$ Consequently, $\|e^{S+iZ_\xi}\|\leq e^{\lambda_{\max}(S)}$. Taking the expectation gives
\begin{equation}\label{eq:pairing-contraction}
    \|H\|\leq\E_\xi[\|e^{S+iZ_\xi}\|]\leq e^{\lambda_{\max}(S)}\leq 1.
\end{equation}
This bound holds without assuming that the \(X_a\) commute or are small.

To compare RR with SGD, let $\rho=\|G\|>0$ and define the normalized update matrices $\widetilde X_a=\rho^{-1}A_a-I$. Then $\widetilde S=n(\rho^{-1}G-I)\preceq0$, and the normalized SGD operator satisfies $\|\rho^{-n}G^n\|=1$. If $\max_a\|\widetilde X_a\|<1$, the decomposition gives
\[
\rho^{-n}F=\widetilde H+\widetilde C,
\]
with $\|\widetilde H\|\leq1$ by \eqref{eq:pairing-contraction}. Thus, the pure pairing part is non-expansive relative to the normalized SGD operator, regardless of the step-size scaling. Whether this remains true for the full RR operator depends on $\widetilde C$.

\paragraph{A scalar example.}
Let $n$ be even and take $x_i=c/\sqrt n$ for half of the indices and $x_i=-c/\sqrt n$ for the other half, with fixed $c>0$. In this normalized scalar setting, $S=0$, $Q=c^2$, and $G^n=1$. We have
\[
    F_n(c)=\prod_{i=1}^n(1+x_i)
    =\left(1-\frac{c^2}{n}\right)^{n/2}
    \xrightarrow[n\to\infty]{\quad c\text{ fixed}\quad}\ e^{-c^2/2}.
\]
Thus, although $\max_i|x_i|\to0$, the second-order approximation
$1-c^2/2$ retains a nonzero error in the limit. For $c>2$, the approximation has absolute value greater than one, even though $0<F_n(c)<1$ for $n>c^2$.
Under our decomposition, $Z_\xi\sim\mathcal N(0,c^2)$ and
\[
    H=\E_\xi[e^{\mathrm{i}Z_\xi}]
    =e^{-c^2/2}
    =1-\frac{c^2}{2}+\frac{c^4}{8}-\frac{c^6}{48}+\cdots.
\]
Expanding $\log F_n(c)$ then gives
\[
    C=F_n(c)-H
    =-\frac{c^4}{4n}e^{-c^2/2}+O(n^{-2}).
\]
As Figure~\ref{fig:decomposition-structure} illustrates, the
second-order approximation discards all terms of degree four and above, including components that persist as $n\to\infty$.
Our decomposition collects the pure pairing terms at every degree into $H$, recovering the limiting contraction $e^{-c^2/2}$ and leaving a remainder that vanishes as $n\to\infty$.

\begin{figure}[t]
\centering
\resizebox{.99\linewidth}{!}{%
\begin{tikzpicture}[
  x=1cm,y=1cm,font=\small,
  every node/.style={inner sep=1pt,outer sep=0pt},
  retained/.style={draw=black,line width=.65pt},
  remainder/.style={draw=black,line width=.65pt,dash pattern=on 3pt off 2pt},
  group brace/.style={draw=black,line width=.45pt,decorate,decoration={brace,amplitude=3pt}},
  sum brace/.style={draw=black,line width=.45pt,decorate,decoration={brace,mirror,amplitude=3pt}}
]
\begin{scope}
  \node[font=\small\bfseries] at (3.72,.72) {(a) Decomposition by Taylor expansion};
  \begin{scope}[yshift=.55cm]
  \node[font=\scriptsize] at (.30,-.35) {Degree};
  \node[font=\scriptsize] at (2.95,-.35) {Taylor expansion};
  \draw[line width=.4pt] (-.06,-.65) -- (7.42,-.65);
  \draw[retained] (.80,-.82) rectangle (5.10,-2.35);
  \draw[remainder] (.80,-2.54) rectangle (5.10,-6.05);
  \foreach \degree/\yy in {0/-1.15,2/-1.88,4/-3.01,6/-4.01,8/-5.01}{\node at (.30,\yy) {$\degree$};}
  \node at (.30,-5.73) {$\vdots$};
  \node at (2.95,-1.15) {$1$};
  \node at (2.95,-1.88) {$\displaystyle\mathllap{-}\frac{c^2}{2}$};
  \begin{scope}[xshift=-.705cm]
  \node[anchor=west,inner xsep=0pt] at (2.90,-3.01) {$\displaystyle\mathclap{\frac{c^4}{8}}\hspace{.20cm}{}-{}\mathrlap{\frac{c^4}{4n}}$};
  \node[anchor=west,inner xsep=0pt] at (2.90,-4.01) {$\displaystyle\mathclap{\mathllap{-}\frac{c^6}{48}}\hspace{.20cm}{}+{}\mathrlap{\frac{c^6}{8n}-\frac{c^6}{6n^2}}$};
  \node[anchor=west,inner xsep=0pt] at (2.90,-5.01) {$\displaystyle\mathclap{\frac{c^8}{384}}\hspace{.20cm}{}+{}\mathrlap{O\left(\frac{c^8}{n}\right)}$};
  \end{scope}
  \node at (2.95,-5.73) {$\vdots$};
  \draw[group brace] (5.28,-.86) -- (5.28,-2.31);
  \node[anchor=west,align=left,font=\footnotesize,text width=1.92cm] at (5.60,-1.585) {Second-order\\approximation};
  \draw[group brace] (5.28,-2.58) -- (5.28,-6.01);
  \node[anchor=west,align=left,font=\footnotesize,text width=1.92cm] at (5.60,-4.295) {Remainder};
  \end{scope}
\end{scope}
\begin{scope}[xshift=8.05cm]
  \node[font=\small\bfseries] at (3.72,.72) {(b) Our decomposition};
  \begin{scope}[yshift=.55cm]
  \node[font=\scriptsize] at (.30,-.35) {Degree};
  \node[font=\scriptsize] at (2.075,-.35) {Pure pairings};
  \node[font=\scriptsize] at (5.50,-.35) {Long cycles};
  \draw[line width=.4pt] (-.06,-.65) -- (7.45,-.65);
  \draw[retained] (.80,-.82) rectangle (3.35,-6.05);
  \draw[remainder] (3.55,-.82) rectangle (7.45,-6.05);
  \foreach \degree/\yy in {0/-1.15,2/-1.88,4/-3.01,6/-4.01,8/-5.01}{\node at (.30,\yy) {$\degree$};}
  \node at (.30,-5.73) {$\vdots$};
  \node at (2.075,-1.15) {$1$};
  \node at (2.075,-1.88) {$\displaystyle\mathllap{-}\frac{c^2}{2}$};
  \node at (2.075,-3.01) {$\displaystyle\frac{c^4}{8}$};
  \node at (2.075,-4.01) {$\displaystyle\mathllap{-}\frac{c^6}{48}$};
  \node at (2.075,-5.01) {$\displaystyle\frac{c^8}{384}$};
  \node at (2.075,-5.73) {$\vdots$};
  \node at (5.50,-1.15) {$0$};
  \node at (5.50,-1.88) {$0$};
  \node at (5.50,-3.01) {$\displaystyle\mathllap{-}\frac{c^4}{4n}$};
  \node at (5.50,-4.01) {$\displaystyle\frac{c^6}{8n}-\frac{c^6}{6n^2}$};
  \node at (5.50,-5.01) {$\displaystyle O\left(\frac{c^8}{n}\right)$};
  \node at (5.50,-5.73) {$\vdots$};
  \draw[sum brace] (.84,-6.19) -- (3.31,-6.19);
  \draw[sum brace] (3.59,-6.19) -- (7.41,-6.19);
  \node at (2.075,-6.70) {$\displaystyle H=e^{-c^2/2}$};
  \node at (5.50,-6.70) {$\displaystyle C=O(n^{-1})$};
  \end{scope}
\end{scope}
\end{tikzpicture}%
}%
\caption{Two decompositions of the same expansion $F_n(c)=\prod_{i=1}^n(1+x_i)=\left(1-\frac{c^2}{n}\right)^{n/2}$.}
\label{fig:decomposition-structure}
\end{figure}


\section{When Random Reshuffling Beats SGD}
\label{sec_when}

The previous section shows that pairwise interactions induce a contractive component $H$. To compare RR with SGD, we need to understand how much of this contraction is preserved in the presence of long cycles. The main difficulty is that $H$ need not contract uniformly. In directions where $H$ contracts only weakly, $C$ must be correspondingly small. In this section, we show that this balance holds for step sizes up to order $1/\sqrt{n}$, and we construct a counterexample showing that this order cannot be improved.

\begin{remark}
The dependence of the admissible step size on $n$ has been a longstanding issue in the analysis of RR. Classical convergence analyses for smooth convex finite sums often require $\alpha\lesssim 1/n$ \cite{haochen2019random,ahn2020sgd,mishchenko2020random,safran2020good}. From the matrix inequality perspective, \cite{yun2021open} asked whether RR dominates SGD with sufficiently small step sizes. More recently, \cite{peng2026resolution} presented a resolution to the conjecture with $\alpha\lesssim 1/n^2$.
\end{remark}

Recall that $H=\mathbb E_\xi[e^{S+\mathrm{i}Z_\xi}]$ satisfies $\|H\|\le 1$. However, a small $\|C\|$ alone does not ensure that $\|H+C\|\le 1$. We need to quantify how far $H$ is from the identity, and then to control $C$ relative to this difference. The following lemmas provides the required estimate.

\begin{restatable}{lemma}{lemmaa}
\label{lem:gaussian}
Let $S\preceq0$ and let $X_i$ be real symmetric, with
$Q=\sum_iX_i^2\preceq zI$ and $0\le z\le1/256$. Put $c=\|S\|$ and
$Z_{\xi}=\sum_i \xi_iX_i$, $H=\mathbb E_{\xi}[e^{S+\mathrm{i}Z_{\xi}}]$, where $\xi_i\overset{\mathrm{i.i.d.}}{\sim}\mathcal N(0,1)$.
Then $H$ is real symmetric and
\begin{equation}\label{eq:coercivity}
 I-H\succeq\frac1{16}\left(I-e^{S}+\frac{Q}{1+c}\right).
\end{equation}
\end{restatable}

The two terms on the right-hand side of eq.~\eqref{eq:coercivity} correspond to two sources of contraction. The first comes from the negative semidefinite matrix $S$, while the second comes from the Gaussian perturbation associated with the pairings. In particular, even when $Sv=0$, the Gaussian perturbation may still contribute to contraction along $v$ through $v^\top Qv=\sum_i\|{X_iv}\|^2$. The factor $1/(1+c)$ accounts for the interaction between the perturbation and $S$. Importantly, the estimate does not require $c$ to be small. When $\delta=\max_i\|{X_i}\|$ is of order $1/\sqrt n$, the bound $c\le n\delta$ can be as large as order $\sqrt n$, whereas $\|{Q}\| \le n\delta^2$ remains bounded. This is precisely the regime in which an expansion in powers of $S$ is no longer useful.

We next bound $C=F-H$ in terms of the same two quantities, $S$ and $Q$, that appear in Lemma~\ref{lem:gaussian}.

\begin{restatable}{lemma}{lemmab}
\label{lem:cycles}
Let $X_i$ be real symmetric, with $S=\sum_iX_i\preceq0$, $0<\delta=\max_i\|{X_i}\| \le1/(16\sqrt n)$, and $z=n\delta^2$. Define $F,H,Q$ as before.
Then, for any $v\in\mathbb R^d$, with $p=v^\top(I-e^{S})v$ and $q=v^\top Qv$,
\begin{equation}\label{eq:remainder}
 |v^\top(F-H)v|\le\delta(q+zp),\qquad
 \|{F-e^{S}}\|\le\frac1{255}.
\end{equation}
\end{restatable}

To understand the factor $\delta$ in the first bound, recall from Section~\ref{sec:decomposition} that a derangement $\pi\in\mathcal D_m$ with $c(\pi)$ cycles contributes at most $n^{c(\pi)}\delta^m/m!$ to the norm of $F-e^S$. Each cycle of length $\ell$ thus contributes a factor $n\delta^\ell$. For pairings, this factor is $n\delta^2=z$, whereas for long cycles it is at most $z\delta$. Consequently, any term in $C$ contains at least one additional factor of $\delta$ relative to the corresponding cycle weights of $H$.

Combining the two lemmas, we have the following main result.

\begin{restatable}{theorem}{maintheorema}
\label{thm:sufficient}
Let $n\ge2$. For $i\in[n]$, if $(1-\alpha)I\preceq A_i\preceq I$ and $0\le\alpha\le\frac1{16\sqrt n+1}$,
then $\|F\| \le \|G^n\|$.
\end{restatable}

The proof first normalizes the matrices by $\rho=\|{G}\|$,
so that the norm of the expected SGD update over one epoch
becomes one. For this proof, we set $X_i=\rho^{-1}A_i-I$
and let $F$ denote the expected product of the normalized
matrices. Then $S=\sum_iX_i\preceq 0$ and
$\delta=\max_i\|{X_i}\|\leq\alpha/(1-\alpha)$.
Applying Lemmas~\ref{lem:gaussian} and~\ref{lem:cycles} gives
\[
    v^\top(I-F)v
    \geq \left(\frac{1}{16}-\delta z\right)p
    +\left(\frac{1}{16(1+c)}-\delta\right)q.
\]
Since $c\leq n\delta$, the coefficient of $q$ is nonnegative
whenever $\delta(1+n\delta)\leq 1/16$.
Together with $z=n\delta^2\leq 1/256$, this explains why
a step size of order $1/\sqrt n$ is sufficient.
The second bound in Lemma~\ref{lem:cycles} gives
$F\succeq-I/255$. Since $F$ is symmetric, these bounds
imply $\|{F}\|\leq 1$, completing the norm comparison. 

Since $F$ and $G$ are symmetric, Theorem~\ref{thm:sufficient} immediately implies $\|{F^K}\| \le \|{G^{nK}}\|$ for every integer $K\ge1$. Thus, the sufficient step size does not shrink with the number of epochs.

Theorem~\ref{thm:sufficient} improves the sufficient step-size scale in \cite{peng2026resolution} from $1/n^2$ to $1/\sqrt n$. The following theorem shows that the $1/\sqrt n$ scale is not an artifact of the analysis, and cannot be further improved.

\begin{restatable}{theorem}{maintheoremb}
\label{thm:obstruction}
For every sufficiently large $n$, let $t_n=\sqrt{n-1}\tan\frac\pi n$ and $\alpha_n^{\mathrm{fail}}=\frac{2t_n}{1+t_n}$.
There exist symmetric $n\times n$ matrices $0\preceq M_i\preceq I$ such that,
at $\alpha=\alpha_n^{\mathrm{fail}}$, the matrices $A_i=I-\alpha M_i$ are positive definite,
satisfy $(1-\alpha_n^{\mathrm{fail}})I\preceq A_i\preceq I$, and obey
$\|{F^K}\|>\|{G^{nK}}\|$ for every integer $K\ge1$.
Let $\alpha_*(n)$ be the supremum of the step sizes $\alpha\in[0,1]$ for which
the one-epoch inequality holds in every dimension for every collection
$0\preceq M_i\preceq I$, with $A_i=I-\alpha M_i$. Then
\begin{equation}\label{eq:radius}
 \frac1{16\sqrt n+1}\le\alpha_*(n)\le\frac{2\pi+o(1)}{\sqrt n},
 \qquad \alpha_*(n)=\Theta(n^{-1/2}).
\end{equation}
\end{restatable}

Our counterexample builds on the simplex construction of \cite{de2020random}. Unlike the original counterexample involving singular matrices, we perturb the identity to construct positive definite matrices whose condition numbers converge to one as $n$ increases. In particular, after normalization by $\| G\|$, the expected RR update has a quadratic form along a unit vector equal to
$\operatorname{Re}\left(1+\frac{\mathrm{i}t_n}{\sqrt{n-1}}\right)^n=-\sec^n\left(\frac\pi n\right)<-1.$
Thus, failure occurs through a negative eigenvalue of the normalized expected update. Although each matrix approaches the identity, the ordered products can accumulate a nontrivial effect over an epoch. Since $t_n\sim\pi/\sqrt n$, this construction gives a counterexample at $\alpha_n^{\mathrm{fail}}\sim2\pi/\sqrt n$. The failure persists for all larger admissible step sizes by rescaling the component Hessians.

Theorems~\ref{thm:sufficient} and~\ref{thm:obstruction} establish the optimal order of the step-size threshold for the RS-GD inequality in the COLT 2021 open problem of \cite{yun2021open}. In combination with the refutation of the SS-RS inequality in \cite{peng2026resolution}, these results sharpen the resolution of the original conjecture.

\begin{figure}[t]
    \centering
    \includegraphics[width=0.63\textwidth]{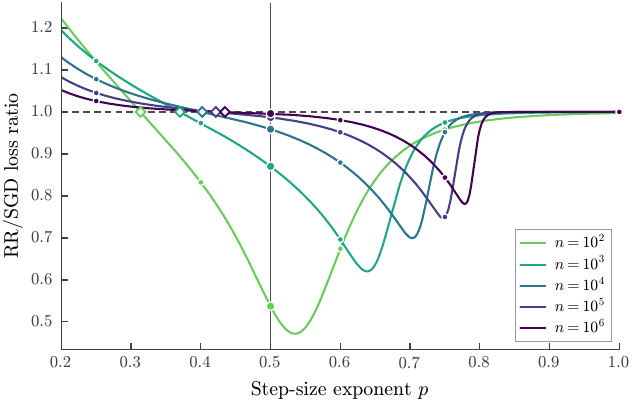}
    \caption{Comparison of RR and SGD on a smooth, strongly convex quadratic finite sum. We plot the expected loss ratio
$\mathbb E[f(x_n^{\mathrm{RR}})-f^\star]/
\mathbb E[f(x_n^{\mathrm{SGD}})-f^\star]$ with $\alpha=0.9\,n^{-p}$, $p\in[0.2,1]$, and $n\in\{10^2,10^3,10^4,10^5,10^6\}$. RR outperforms SGD wherever the curves lie below the dashed line. The vertical line highlights $p=1/2$.}
    \label{fig1}
\end{figure}

We complement our theoretical results with a numerical experiment. Figure~\ref{fig1} compares RR and SGD across different step-size scales. For large step sizes, RR has a larger expected loss than SGD. As step sizes decrease, RR
starts to outperform SGD, with the crossover approaches $p=1/2$ as $n$ grows. The experiment is not a direct verification of Theorems~\ref{thm:sufficient} and~\ref{thm:obstruction}, which compare RR and SGD using matrix inequalities. The experiment compares the two methods in terms of their expected losses. Although the two comparisons are different, the experiment exhibits a similar dependence on the step-size scale.

\section{Conclusion}

We studied why and when RR outperforms SGD by decomposing its expected update operator according to the cycle structure of permutations. We showed that pairwise interactions among sample indices appear at all orders and collectively induce a contraction. Whether RR outperforms SGD depends on the balance between this contraction and the contribution from longer cycles. This balance is governed by the step size. We established that RR beats SGD for step sizes up to order $n^{-1/2}$, and showed through a counterexample that this order is optimal. An interesting direction for future work is to design sampling algorithms that exploit the contraction from pairwise interactions while mitigating the effect of longer cycles.

\paragraph{AI Disclosure} The proof was developed with assistance from GPT-6 Astra. It was verified and rewritten by the author. The author takes full responsibility for the correctness, presentation, and communication of the results.

\bibliographystyle{alpha}
\bibliography{ref}

@article{wick1950evaluation,
  title={The evaluation of the collision matrix},
  author={Wick, Gian-Carlo},
  journal={Physical review},
  volume={80},
  number={2},
  pages={268},
  year={1950},
  publisher={APS}
}

@article{isserlis1918formula,
  title={On a formula for the product-moment coefficient of any order of a normal frequency distribution in any number of variables},
  author={Isserlis, Leon},
  journal={Biometrika},
  volume={12},
  number={1/2},
  pages={134--139},
  year={1918},
  publisher={JSTOR}
}

@book{flajolet2009analytic,
  title={Analytic Combinatorics},
  author={Flajolet, Philippe and Sedgewick, Robert},
  year={2009},
  publisher={Cambridge University Press},
  doi={10.1017/CBO9780511801655},
  url={https://ac.cs.princeton.edu/home/AC.pdf}
}

@book{olver2010nist,
  title={{NIST} Handbook of Mathematical Functions},
  editor={Olver, Frank W. J. and Lozier, Daniel W. and Boisvert, Ronald F. and Clark, Charles W.},
  year={2010},
  publisher={Cambridge University Press},
  url={https://dlmf.nist.gov/}
}

@article{li2010new,
  title={A new sieve for distinct coordinate counting},
  author={Li, Jiyou and Wan, Daqing},
  journal={Science China Mathematics},
  volume={53},
  number={9},
  pages={2351--2362},
  year={2010},
  doi={10.1007/s11425-010-3121-9},
  url={https://webapps.math.uci.edu/~dwan/sieve.pdf}
}

@article{phillips1953perturbation,
  title={Perturbation theory for semi-groups of linear operators},
  author={Phillips, Ralph S.},
  journal={Transactions of the American Mathematical Society},
  volume={74},
  number={2},
  pages={199--221},
  year={1953},
  doi={10.2307/1990879},
  url={https://www.jstor.org/stable/1990879}
}

@book{janson1997gaussian,
  title={Gaussian {Hilbert} Spaces},
  author={Janson, Svante},
  series={Cambridge Tracts in Mathematics},
  volume={129},
  year={1997},
  publisher={Cambridge University Press},
  doi={10.1017/CBO9780511526169}
}

@article{beneventano2023trajectories,
  title={On the trajectories of sgd without replacement},
  author={Beneventano, Pierfrancesco},
  journal={arXiv preprint arXiv:2312.16143},
  year={2023}
}

@article{smith2021origin,
  title={On the origin of implicit regularization in stochastic gradient descent},
  author={Smith, Samuel L and Dherin, Benoit and Barrett, David GT and De, Soham},
  journal={arXiv preprint arXiv:2101.12176},
  year={2021}
}

@article{peng2026resolution,
  title={A Resolution of the {SS--RS--GD} Inequalities},
  author={Peng, Binghui},
  journal={arXiv preprint arXiv:2607.22620},
  year={2026},
  doi={10.48550/arXiv.2607.22620}
}

@inproceedings{liu2025note,
  title={A Note on Arithmetic--Geometric Mean Inequality for Well-Conditioned Matrices},
  author={Liu, Xingtu},
  booktitle={2025 59th Annual Conference on Information Sciences and Systems (CISS)},
  pages={1--3},
  year={2025},
  organization={IEEE}
}

@article{israel2016arithmetic,
  title={An arithmetic--geometric mean inequality for products of three matrices},
  author={Israel, Arie and Krahmer, Felix and Ward, Rachel},
  journal={Linear Algebra and its Applications},
  volume={488},
  pages={1--12},
  year={2016},
  publisher={Elsevier}
}

@inproceedings{yun2021open,
  title={Open problem: Can single-shuffle SGD be better than reshuffling SGD and gd?},
  author={Yun, Chulhee and Sra, Suvrit and Jadbabaie, Ali},
  booktitle={Conference on Learning Theory},
  pages={4653--4658},
  year={2021},
  organization={PMLR}
}

@article{de2020random,
  title={Random reshuffling is not always better},
  author={De Sa, Christopher M},
  journal={Advances in Neural Information Processing Systems},
  volume={33},
  pages={5957--5967},
  year={2020},
  url={https://papers.neurips.cc/paper_files/paper/2020/file/42299f06ee419aa5d9d07798b56779e2-Paper.pdf}
}

@inproceedings{lai2020recht,
  title={Recht-r{\'e} noncommutative arithmetic-geometric mean conjecture is false},
  author={Lai, Zehua and Lim, Lek-Heng},
  booktitle={International Conference on Machine Learning},
  pages={5608--5617},
  year={2020},
  organization={PMLR}
}

@article{zhang2018note,
  title={A note on the matrix arithmetic-geometric mean inequality},
  author={Zhang, Teng},
  journal={The Electronic Journal of Linear Algebra},
  volume={34},
  pages={283--287},
  year={2018}
}

@article{recht2012beneath,
  title={Beneath the valley of the noncommutative arithmetic-geometric mean inequality: conjectures, case-studies, and consequences},
  author={Recht, Benjamin and R{\'e}, Christopher},
  journal={arXiv preprint arXiv:1202.4184},
  year={2012}
}

@incollection{bengio2012practical,
  title={Practical recommendations for gradient-based training of deep architectures},
  author={Bengio, Yoshua},
  booktitle={Neural networks: Tricks of the trade: Second edition},
  pages={437--478},
  year={2012},
  publisher={Springer}
}

@inproceedings{nagaraj2019sgd,
  title={SGD without replacement: Sharper rates for general smooth convex functions},
  author={Nagaraj, Dheeraj and Jain, Prateek and Netrapalli, Praneeth},
  booktitle={International Conference on Machine Learning},
  pages={4703--4711},
  year={2019},
  organization={PMLR}
}

@inproceedings{haochen2019random,
  title={Random shuffling beats SGD after finite epochs},
  author={Haochen, Jeff and Sra, Suvrit},
  booktitle={International Conference on Machine Learning},
  pages={2624--2633},
  year={2019},
  organization={PMLR}
}

@article{ahn2020sgd,
  title={Sgd with shuffling: optimal rates without component convexity and large epoch requirements},
  author={Ahn, Kwangjun and Yun, Chulhee and Sra, Suvrit},
  journal={Advances in Neural Information Processing Systems},
  volume={33},
  pages={17526--17535},
  year={2020}
}

@article{mishchenko2020random,
  title={Random reshuffling: Simple analysis with vast improvements},
  author={Mishchenko, Konstantin and Khaled, Ahmed and Richt{\'a}rik, Peter},
  journal={Advances in neural information processing systems},
  volume={33},
  pages={17309--17320},
  year={2020}
}

@inproceedings{rajput2020closing,
  title={Closing the convergence gap of SGD without replacement},
  author={Rajput, Shashank and Gupta, Anant and Papailiopoulos, Dimitris},
  booktitle={International Conference on Machine Learning},
  pages={7964--7973},
  year={2020},
  organization={PMLR}
}

@inproceedings{safran2020good,
  title={How good is SGD with random shuffling?},
  author={Safran, Itay and Shamir, Ohad},
  booktitle={Conference on Learning Theory},
  pages={3250--3284},
  year={2020},
  organization={PMLR}
}

@article{gurbuzbalaban2021random,
  title={Why random reshuffling beats stochastic gradient descent},
  author={G{\"u}rb{\"u}zbalaban, Mert and Ozdaglar, Asu and Parrilo, Pablo A},
  journal={Mathematical Programming},
  volume={186},
  number={1},
  pages={49--84},
  year={2021},
  publisher={Springer}
}

@article{garrigos2023handbook,
  title={Handbook of convergence theorems for (stochastic) gradient methods},
  author={Garrigos, Guillaume and Gower, Robert M},
  journal={arXiv preprint arXiv:2301.11235},
  year={2023}
}

@InProceedings{liu2026random,
  title = 	 {Random Reshuffling Dominates Stochastic Gradient Descent},
  author =       {Liu, Zijian},
  booktitle = 	 {Proceedings of Thirty Ninth Conference on Learning Theory},
  pages = 	 {4859--4882},
  year = 	 {2026},
  volume = 	 {336},
  publisher =    {PMLR}
}

@incollection{bottou2012stochastic,
  title={Stochastic gradient descent tricks},
  author={Bottou, L{\'e}on},
  booktitle={Neural networks: tricks of the trade: second edition},
  pages={421--436},
  year={2012},
  publisher={Springer}
}

@inproceedings{bottou2009curiously,
  title={Curiously fast convergence of some stochastic gradient descent algorithms},
  author={Bottou, L{\'e}on},
  booktitle={Proceedings of the symposium on learning and data science, Paris},
  volume={8},
  pages={2624--2633},
  year={2009}
}

@article{robbins1951stochastic,
  title={A stochastic approximation method},
  author={Robbins, Herbert and Monro, Sutton},
  journal={The annals of mathematical statistics},
  pages={400--407},
  year={1951},
  publisher={JSTOR}
}

\clearpage
\appendix

\section{Omitted Proofs}

\subsection{Proof of Proposition \ref{prop:integral}}

\propositiona*

\begin{proof}
Expanding $e^{t_jS}=\sum_{r_j\geq 0}t_j^{r_j}S^{r_j}/r_j!$,
we obtain $W_\pi(r)$ with coefficient
$\prod_{j=0}^m t_j^{r_j}/r_j!$ for each $r$.
Integrating this coefficient over $\Delta_m$ and applying
\cref{eq:moment} gives exactly \cref{eq:Jpi}.
Termwise integration is justified by the absolute and uniform
convergence of the exponential series on $\Delta_m$.
\end{proof}

\subsection{Proof of Proposition \ref{prop:cycle-expansion}}

\propositionb*

\begin{proof}
The identity permutation at degree $k$ contributes
$S^k/k!$. Summing over all degrees gives $e^S$.
Every non-identity permutation $\tau$ corresponds to
a unique pair $(\pi,r)$, with
$\mathcal A_\tau=W_\pi(r)$ and
$\operatorname{sgn}(\tau)=\operatorname{sgn}(\pi)$.
For each $\pi$, summing over all possible $r$ gives
$\operatorname{sgn}(\pi)J_\pi$.
To justify the rearrangement of the series, note that
$\|\mathcal A_\tau\|\leq n^{c(\tau)}\delta^k$ for
$\tau\in\mathcal S_k$. Using $\sum_{\tau\in\mathcal S_k}n^{c(\tau)}=n(n+1)\cdots(n+k-1)$, we have $\sum_{k\geq 0}\frac{1}{k!}
\sum_{\tau\in\mathcal S_k}\|\mathcal A_\tau\|
\leq \sum_{k\geq 0}\binom{n+k-1}{k}\delta^k
=(1-\delta)^{-n}<\infty$.
This establishes absolute convergence.
\end{proof}

\subsection{Proof of Proposition \ref{prop:gaussian-representation}}

\propositiongr*

\begin{proof}
The Dyson series \cite{phillips1953perturbation} gives $e^{S+\mathrm{i}Z_\xi} =e^S+\sum_{m\geq1}\mathrm{i}^m \int_{\Delta_m}E_0Z_\xi E_1Z_\xi\cdots Z_\xi E_m\,dt,$ where  $E_j=e^{t_jS}$. By Wick's formula, the odd terms have zero expectation, while the
term with $m=2r$ has expectation
$(-1)^r\sum_{\pi\in\mathcal P_{2r}}J_\pi$.
Summing these terms recovers $H$ in \cref{eq:HC}. Termwise expectation is justified because the sum of the norms
of the terms is bounded by $e^{\|Z_\xi\|}$, which is integrable since
$\|Z_\xi\|\leq\sum_a|\xi_a|\|X_a\|$.
\end{proof}

\subsection{Proof of Theorem \ref{thm:sufficient}}

\maintheorema*

\begin{proof}
Let $F$ and $G$ be the expected update matrices from Section~\ref{sec_1},
and put $\rho=\|G\|$. Since $\rho\geq 1-\alpha>0$, we can normalize
$A_i$ by setting $\widetilde X_i=\rho^{-1}A_i-I$.
Write $\widetilde S=\sum_i\widetilde X_i$ and
$\widetilde Q=\sum_i\widetilde X_i^2$. Lemma~\ref{sup:normalization} gives
\begin{equation}\label{eq:normalization}
    -\widetilde S=n(I-\rho^{-1}G)\succeq0,
    \qquad \delta=\max_i\|\widetilde X_i\|\leq\frac{\alpha}{1-\alpha}.
\end{equation}
The normalized expected RR update is
\begin{equation}\label{eq:F}
    \widetilde F=\mathbb E_\sigma\bigl[(I+\widetilde X_{\sigma(1)})\cdots(I+\widetilde X_{\sigma(n)})\bigr]=\rho^{-n}F.
\end{equation}
It is enough to show $\|\widetilde F\|\leq1$, since symmetry then gives
the comparison for every $K\geq1$.

If $\delta=0$, then $\widetilde F=I$. Otherwise,
$\delta\leq1/(16\sqrt n)$, $z=n\delta^2\leq1/256$, and
$c=\|\widetilde S\|\leq n\delta$.
For $v\in\mathbb R^d$, set
$p=v^\top(I-e^{\widetilde S})v$ and $q=v^\top\widetilde Qv$.
Applying Lemmas~\ref{lem:gaussian} and~\ref{lem:cycles} to the normalized matrices gives
\[
    v^\top(I-\widetilde F)v\geq
    \left(\frac1{16}-\delta z\right)p+
    \left(\frac1{16(1+c)}-\delta\right)q\geq0.
\]
Both coefficients are nonnegative: $\delta z\leq1/4096$, and
\[
    \delta(1+c)\leq\delta+n\delta^2
    \leq\frac1{16\sqrt2}+\frac1{256}<\frac1{16}.
\]
Thus $\widetilde F\preceq I$. The second bound in \cref{eq:remainder},
together with $e^{\widetilde S}\succeq0$, gives
$\widetilde F\succeq-I/255$. Hence $\|\widetilde F\|\leq1$, and
\cref{eq:F} implies $\|F\|\leq\rho^n=\|G^n\|$.
\end{proof}

\subsection{Proof of Theorem \ref{thm:obstruction}}

\maintheoremb*

\begin{proof}
Let $D_i,e,v_i$, and $\lambda_k$ be as in Lemma~\ref{sup:desa},
and set $B_i=(1-t)I+tD_i$ for $0<t<1$.
Using the averaged products $\mathcal F_k$ defined in that lemma,
Lemma~\ref{sup:binomial} gives
\[
    e^\top\mathcal F_n(B)e
    =\sum_{k=0}^n\binom nk(1-t)^{n-k}t^k\lambda_k
    =\operatorname{Re}\left(1+\frac{\mathrm{i}t}{\sqrt{n-1}}\right)^n.
\]
Take $t=t_n=\sqrt{n-1}\tan(\pi/n)$.
For all sufficiently large $n$, $0<t_n<1$, and the last expression equals
$-\sec^n(\pi/n)<-1$.
Since $D_i=I+ev_i^\top+v_ie^\top$, the matrices
$A_i=B_i/(1+t_n)$ satisfy
\[
    A_i=I-\alpha_n^{\mathrm{fail}}M_i,
    \qquad M_i=\frac{I-ev_i^\top-v_ie^\top}{2},
    \qquad 0\preceq M_i\preceq I.
\]
Moreover, $\frac{1-t_n}{1+t_n}I\preceq A_i\preceq I$ and
$G=(1+t_n)^{-1}I$. Therefore,
\[
    \|F\|\geq|e^\top Fe|
    =\frac{\sec^n(\pi/n)}{(1+t_n)^n}
    >\frac1{(1+t_n)^n}=\|G^n\|.
\]
As $F$ is symmetric and $G$ is a scalar multiple of $I$, this also gives
$\|F^K\|=\|F\|^K>\|G^{nK}\|$ for every $K\geq1$.

For any $\alpha\geq\alpha_n^{\mathrm{fail}}$, replacing $M_i$ by
$(\alpha_n^{\mathrm{fail}}/\alpha)M_i$ leaves the update matrices unchanged.
Thus the inequality also fails at every larger step size.
Combining this observation with Theorem~\ref{thm:sufficient} and
$\alpha_n^{\mathrm{fail}}\sim2\pi/\sqrt n$ proves \cref{eq:radius}.
\end{proof}

\subsection{Proof of Lemma \ref{lem:gaussian}}

\lemmaa*

\begin{proof}
Let $\mathcal H=L^2(\gamma_n;\mathbb C^d)$, where $\gamma_n$ is the
standard Gaussian measure. For a trajectory $y$, write
\[
    \|y\|_L^2=\int_0^1\|y(t)\|_{\mathcal H}^2\,dt,
    \qquad
    \|y\|_E^2=\int_0^1\|(-S)^{1/2}y(t)\|_{\mathcal H}^2\,dt
    +\tfrac12\|y(1)\|_{\mathcal H}^2.
\]

\paragraph{Gaussian multiplication}
Let $D_i,D_i^*$ be the Hermite operators in Lemma~\ref{sup:hermite},
and set $B=\sum_iX_iD_i$. Multiplication by $Z_\xi$ is then $B+B^*$.
For a polynomial $f$ of degree at most $k$, $Q\preceq zI$ and
Lemma~\ref{sup:hermite}(ii) give
$\|Bf\|_{\mathcal H}^2\leq z\sum_i\|D_if\|_{\mathcal H}^2
\leq zk\|f\|_{\mathcal H}^2$.
The commutation identity in the same lemma gives
\[
    \|B^*f\|_{\mathcal H}^2
    =\langle f,Qf\rangle_{\mathcal H}
    +\sum_{i,j}\langle X_iD_jf,X_jD_if\rangle_{\mathcal H}
    \leq z(k+1)\|f\|_{\mathcal H}^2.
\]
The last inequality follows from Cauchy--Schwarz, since the arrays
$(X_iD_jf)_{i,j}$ and $(X_jD_if)_{i,j}$ have the same squared norm,
bounded by $zk\|f\|_{\mathcal H}^2$. Consequently,
\begin{equation}\label{eq:chaos}
    \|Z_\xi f\|_{\mathcal H}
    \leq(\sqrt k+\sqrt{k+1})\sqrt z\,\|f\|_{\mathcal H}
    \leq2\sqrt{(k+1)z}\,\|f\|_{\mathcal H}.
\end{equation}

\paragraph{Higher-order terms}
Define $(\mathcal Kf)(t)=\int_0^t e^{(t-s)S}f(s)\,ds$.
Lemma~\ref{sup:energy}(i)--(ii) gives
\begin{equation}\label{eq:K}
    \|\mathcal Kf\|_L\leq\|f\|_L,
    \qquad \|\mathcal Kf\|_E^2
    =\operatorname{Re}\int_0^1\langle\mathcal Kf(t),f(t)\rangle_{\mathcal H}\,dt
    \leq\|f\|_L^2.
\end{equation}
Fix $v\in\mathbb R^d$. By Theorem~\ref{sup:duhamel},
$u(t,\xi)=e^{t(S+\mathrm{i}Z_\xi)}v=\sum_{k\geq0}u_k(t,\xi)$, where
\[
    u_0(t)=e^{tS}v,
    \qquad u_k=\mathrm{i}\mathcal K(Z_\xi u_{k-1})\quad(k\geq1).
\]
Each $u_k$ is a polynomial of degree at most $k$ in $\xi$.
Put $L_1=\|u_1\|_L$ and $E_1=\|u_1\|_E$.
Iterating \cref{eq:chaos} over the ordered insertion times, and using
\cref{eq:K} at the last insertion for the second bound, gives
\[
    \|u_k\|_L\leq\frac{(2\sqrt z)^{k-1}\sqrt{k!}}{(k-1)!}L_1
    \quad(k\geq1),
    \qquad
    \|u_k\|_E\leq\frac{(2\sqrt z)^{k-1}\sqrt{k!}}{(k-2)!}L_1
    \quad(k\geq2).
\]
Here the convolution kernel for $k-1$ insertions has $L^1[0,1]$ norm
$1/(k-1)!$. In the second bound, the first coefficient is at most $3\sqrt z$.
The ratio of consecutive coefficients is
$2\sqrt z\sqrt{k+1}/(k-1)\leq\sqrt3/8<1/4$, so
\begin{equation}\label{eq:tail}
    \sum_{k\geq2}\|u_k\|_E\leq4\sqrt z\,L_1.
\end{equation}
These expansions are first taken for fixed $\xi$.
The bound $\|u_k(t,\xi)\|\leq\|Z_\xi\|^k\|v\|/k!$ for $0\leq t\leq1$,
together with $\|Z_\xi\|\leq\sum_i|\xi_i|\|X_i\|$ and
Lemma~\ref{sup:hermite}(iv), justifies termwise expectation and integration.

\paragraph{The first-order term}
Set $p=v^\top(I-e^S)v$ and $q=v^\top Qv$. Define
\[
    w(t)=\mathrm{i}\phi_t(-S)Z_\xi v,
    \qquad \phi_t(x)=\frac{1-e^{-tx}}x\quad(x>0),
    \qquad \phi_t(0)=t.
\]
For $0\leq s\leq1$, the spectral theorem gives
$\|(e^{sS}-I)v\|^2\leq p$.
Since $u_1-w=\mathrm{i}\mathcal K\bigl(Z_\xi(e^{sS}-I)v\bigr)$,
\cref{eq:K} and $Q\preceq zI$ imply
\begin{equation}\label{eq:forcingerror}
    \|u_1-w\|_L\leq\sqrt{zp},
    \qquad \|u_1-w\|_E\leq\sqrt{zp}.
\end{equation}
Applying the energy identity in \cref{eq:K} to $w$ gives
\[
    \|w\|_E^2=\sum_i v^\top X_i a(-S)X_i v,
    \qquad a(x)=\int_0^1\phi_t(x)\,dt=\frac{x-1+e^{-x}}{x^2},
    \quad a(0)=\tfrac12.
\]
For $x\geq0$,
$a(x)\geq1/(x+2)\geq1/[2(1+x)]$.
Indeed, $x-2+(x+2)e^{-x}$ vanishes at zero and has derivative
$1-(x+1)e^{-x}\geq0$.
Since $0\preceq-S\preceq cI$, it follows that
$\|w\|_E^2\geq q/[2(1+c)]$.
Also, $0\leq\phi_t(x)\leq1$ for $0\leq t\leq1$, so
$\|w\|_L\leq\|w\|_E$. Together with \cref{eq:forcingerror}, these bounds give
\begin{equation}\label{eq:first}
    L_1\leq E_1+2\sqrt{zp},
    \qquad \frac q{1+c}\leq4E_1^2+4zp.
\end{equation}

\paragraph{The energy estimate}
Since $S$ and $Z_\xi$ are real symmetric, each exponential is symmetric,
and the symmetry of $\xi$ makes $H$ real.
Taking expectations in Lemma~\ref{sup:energy}(iii) gives
\begin{equation}\label{eq:energydeficit}
    v^\top(I-H)v
    =\int_0^1\|(-S)^{1/2}u(t)\|_{\mathcal H}^2\,dt
    +\tfrac12\|u(1)-v\|_{\mathcal H}^2.
\end{equation}
In this expression, the contribution from $u_0$ uses $u_0(1)-v$
in the terminal term and has squared norm $p$.
It is orthogonal to the contribution from $u_1$, whose squared norm is $E_1^2$:
$u_0$ is independent of $\xi$, whereas $u_1$ is centered and linear in $\xi$.
Write $D=p+E_1^2$. The triangle inequality and \cref{eq:tail} give
\[
    \sqrt{v^\top(I-H)v}\geq\sqrt D-4\sqrt z\,L_1
    \geq(1-8\sqrt z)\sqrt D\geq\tfrac12\sqrt D,
\]
where \cref{eq:first} implies
$L_1\leq\sqrt{1+4z}\sqrt D\leq2\sqrt D$.
Finally, $p+q/(1+c)\leq4D$ by \cref{eq:first}, proving \cref{eq:coercivity}.
\end{proof}

\subsection{Proof of Lemma \ref{lem:cycles}}

\lemmab*

\begin{proof}
We use the cycle terms $J_\pi$ and the decomposition $F=H+C$
from Section~\ref{sec:decomposition}.
The Duhamel expansion and Wick-Isserlis formula
(Theorems~\ref{sup:duhamel} and~\ref{sup:wick}) give
\begin{equation}\label{eq:Wick}
    \mathbb E_\xi\bigl[e^{S+\mathrm{i}Z_\xi}\bigr]
    =e^S+\sum_{r\geq1}(-1)^r\sum_{\pi\in\mathcal P_{2r}}J_\pi=H.
\end{equation}
Indeed, Wick's formula imposes the equal-label constraints of each pairing,
and $\mathrm{i}^{2r}=(-1)^r=\operatorname{sgn}(\pi)$.
Thus the Gaussian definition of $H$ agrees with \cref{eq:HC},
and $C$ contains exactly the cycle terms with at least one long cycle.
Termwise expectation is justified by the Gaussian exponential bound
used in the proof of Lemma~\ref{lem:gaussian}.

Fix $v\in\mathbb R^d$, and use $p$ and $q$ from the lemma statement.
For $0\leq s\leq1$, $\|(e^{sS}-I)v\|^2\leq p$ and $Q\preceq zI$ give
\begin{equation}\label{eq:endpoint}
    \left(\sum_i\|X_ie^{sS}v\|^2\right)^{1/2}
    \leq\sqrt q+\|Q^{1/2}(e^{sS}-I)v\|
    \leq\sqrt q+\sqrt{zp}.
\end{equation}
In the integral representation of $v^\top J_\pi v$, retain the first and
last $X_i$ factors. Bound the other $m-2$ factors by $\delta$ and each
exponential by one. Lemma~\ref{sup:endpoint}, followed by
Cauchy--Schwarz over the cycle labels, then gives
\begin{equation}\label{eq:Jbound}
    |v^\top J_\pi v|
    \leq\frac{n^{c(\pi)-1}\delta^{m-2}}{m!}(\sqrt q+\sqrt{zp})^2,
    \qquad \|J_\pi\|\leq\frac{n^{c(\pi)}\delta^m}{m!}.
\end{equation}
To see the factor $n^{c(\pi)-1}$, fix either endpoint.
Summing its squared norm over the label of its cycle gives the sum in
\cref{eq:endpoint}; the other $c(\pi)-1$ cycles each contribute a factor of $n$.
This argument also applies when both endpoints lie in the same cycle.
The factor $1/m!$ is the volume of $\Delta_m$, as in Section~\ref{sec:decomposition}.

Set $\lambda=n\sum_{r\geq2}\delta^r/r$.
By Theorem~\ref{sup:cycleindex}, the total weights of derangements and
pairings are $e^\lambda$ and $e^{z/2}$, respectively.
Summing \cref{eq:Jbound} over the long-cycle terms for $C$, and over
all nonempty derangements for $F-e^S$, gives
\begin{equation}\label{eq:weights}
    |v^\top Cv|\leq\frac{e^\lambda-e^{z/2}}z(\sqrt q+\sqrt{zp})^2,
    \qquad \|F-e^S\|\leq e^\lambda-1.
\end{equation}
Since $z\leq1/256$ and $\delta\leq1/16$,
$\lambda\leq z/[2(1-\delta)]\leq z$ and $e^\lambda\leq256/255$.
Also, $\lambda-z/2\leq z\delta/[3(1-\delta)]$, so
\[
    \frac{e^\lambda-e^{z/2}}z
    \leq\frac{e^\lambda\delta}{3(1-\delta)}<\frac\delta2.
\]
Using $(\sqrt q+\sqrt{zp})^2\leq2(q+zp)$ in \cref{eq:weights} proves
$|v^\top Cv|\leq\delta(q+zp)$.
The other bound follows from $e^\lambda-1\leq1/255$.
\end{proof}

\subsection{Supporting Lemmas}

We present the auxiliary results used in the preceding sections. Throughout, we follow the notation of the main text.

\begin{lemma}[\cite{peng2026resolution}]\label{sup:normalization}
Let $A_1,\ldots,A_n\in\mathbb R^{d\times d}$ be symmetric, with
$(1-\alpha)I\preceq A_i\preceq I$ and $0\leq\alpha<1$.
Let $F,G$ be as in Section~\ref{sec_1}, and put $\rho=\|G\|$.
Then $F=F^\top$, $1-\alpha\leq\rho\leq1$, and, for every integer $K\geq1$,
\[
    \|F^K\|=\|F\|^K,\qquad \|G^{nK}\|=\rho^{nK}.
\]
For $\widetilde X_i=\rho^{-1}A_i-I$, write
$\widetilde S=\sum_i\widetilde X_i$ and $\delta=\max_i\|\widetilde X_i\|$.
Then
\[
    0\preceq-\widetilde S=n(I-\rho^{-1}G)\preceq n\delta I,
    \qquad \delta\leq\frac\alpha{1-\alpha}.
\]
Thus $\|F^K\|\leq\|G^{nK}\|$ for every $K\geq1$ if and only if
$\|\widetilde F\|\leq1$, where $\widetilde F=\rho^{-n}F$.
\end{lemma}

\begin{lemma}[\cite{janson1997gaussian}]\label{sup:hermite}
Let $\xi\sim\mathcal N(0,I_n)$ and $\mathcal H=L^2(\gamma_n;\mathbb C^d)$.
For $\nu\in\mathbb N_0^n$, define
$h_\nu(\xi)=\prod_{i=1}^n\mathrm{He}_{\nu_i}(\xi_i)/\sqrt{\nu_i!}$,
where $\mathrm{He}_j$ is the probabilists' Hermite polynomial of degree $j$.
Let $D_i=\partial_{\xi_i}$ on polynomials. Then:
\begin{enumerate}
\renewcommand{\labelenumi}{(\roman{enumi})}
\setlength{\itemsep}{2pt}
\item The $h_\nu$ form an orthonormal basis of $L^2(\gamma_n)$, and
\[
    D_ih_\nu=\sqrt{\nu_i}\,h_{\nu-e_i},
    \qquad D_i^*h_\nu=\sqrt{\nu_i+1}\,h_{\nu+e_i}.
\]
Here $D_i^*=\xi_i-D_i$ is the adjoint on polynomials, and the first term
is zero when $\nu_i=0$.
\item We have $\xi_i=D_i+D_i^*$ and $D_iD_j^*=D_j^*D_i+\delta_{ij}I$.
For $f=\sum_{|\nu|\leq k}f_\nu h_\nu$ with $f_\nu\in\mathbb C^d$,
\[
    \sum_i\|D_if\|_{\mathcal H}^2
    =\sum_{|\nu|\leq k}|\nu|\,\|f_\nu\|^2
    \leq k\|f\|_{\mathcal H}^2.
\]
\item Constant functions are orthogonal to centered linear functions of $\xi$.
For $a_1,\ldots,a_n\in\mathbb C^d$,
$\mathbb E\|\sum_i\xi_i a_i\|^2=\sum_i\|a_i\|^2$.
\item For $s\in\mathbb R$, $\mathbb E e^{s\xi_i}=e^{s^2/2}$.
Consequently, for $a_i\geq0$,
\[
    \mathbb E\exp\left(\sum_i a_i|\xi_i|\right)
    \leq2^n\exp\left(\frac12\sum_i a_i^2\right)<\infty.
\]
\end{enumerate}
\end{lemma}

\begin{theorem}[\cite{phillips1953perturbation}]\label{sup:duhamel}
Let $A,B\in\mathbb C^{d\times d}$ and suppose $\|e^{tA}\|\leq1$ for $t\geq0$.
Set $U_0(t)=e^{tA}$ and
$U_k(t)=\int_0^t e^{(t-s)A}BU_{k-1}(s)\,ds$ for $k\geq1$.
Then
\[
    e^{t(A+B)}=\sum_{k\geq0}U_k(t),
    \qquad \|U_k(t)\|\leq\frac{t^k\|B\|^k}{k!}.
\]
The series converges absolutely and uniformly on bounded time intervals.
Using the simplex from Section~\ref{sec:decomposition}, we also have
\[
    U_k(t)=t^k\int_{\Delta_k}e^{ts_0A}Be^{ts_1A}\cdots Be^{ts_kA}\,ds
    \quad(k\geq1).
\]
\end{theorem}

\begin{theorem}[\cite{li2010new}]\label{sup:sieve}
Let $D$ be finite, $X\subseteq D^k$, and $f:X\to\mathbb C$.
Write $X_{\ne}=\{x\in X:x_a\ne x_b\text{ for }a\ne b\}$ and,
for $\pi\in\mathcal S_k$, let $X_\pi=\{x\in X:x_a=x_{\pi(a)}\text{ for every }a\}$.
Then
\[
    \sum_{x\in X_{\ne}}f(x)
    =\sum_{\pi\in\mathcal S_k}\operatorname{sgn}(\pi)\sum_{x\in X_\pi}f(x),
    \qquad \operatorname{sgn}(\pi)=(-1)^{k-c(\pi)}.
\]
No symmetry assumption on $X$ or $f$ is needed.
Applying the formula entrywise gives the same identity for matrix-valued $f$,
with the order of each matrix product unchanged.
\end{theorem}

\begin{lemma}[\cite{olver2010nist}]\label{sup:dirichlet}
Let $\Delta_m$ and $dt$ be as in Section~\ref{sec:decomposition}.
For $a_0,\ldots,a_m>0$,
\[
    \int_{\Delta_m}\prod_{j=0}^m t_j^{a_j-1}\,dt
    =\frac{\prod_{j=0}^m\Gamma(a_j)}{\Gamma(\sum_{j=0}^m a_j)}.
\]
Taking $a_j=r_j+1$ gives \cref{eq:moment}; in particular,
$\operatorname{vol}(\Delta_m)=1/m!$.
\end{lemma}

\begin{theorem}[\cite{flajolet2009analytic}]\label{sup:cycleindex}
Let $\operatorname{Cyc}(\pi)$ be the set of cycles of $\pi$.
For cycle weights $w_1,w_2,\ldots$, we have the formal power-series identity
\[
    \sum_{m\geq0}\frac{x^m}{m!}
    \sum_{\pi\in\mathcal S_m}\prod_{\gamma\in\operatorname{Cyc}(\pi)}w_{|\gamma|}
    =\exp\left(\sum_{r\geq1}\frac{w_rx^r}{r}\right).
\]
The identity also holds wherever the series converge absolutely.
For $0\leq\delta<1$, put $z=n\delta^2$ and
$\lambda=n\sum_{r\geq2}\delta^r/r$. Then
\[
    \sum_{m\geq0}\frac{\delta^m}{m!}\sum_{\pi\in\mathcal S_m}n^{c(\pi)}=(1-\delta)^{-n},
    \qquad \sum_{m\geq0}\frac{\delta^m}{m!}\sum_{\pi\in\mathcal D_m}n^{c(\pi)}=e^\lambda,
    \qquad \sum_{m\geq0}\frac{\delta^m}{m!}\sum_{\pi\in\mathcal P_m}n^{c(\pi)}=e^{z/2}.
\]
Each sum includes the empty permutation with weight one.
\end{theorem}

\begin{lemma}[\cite{de2020random}]\label{sup:desa}
Let $n\geq2$, $e=\mathbf1/\sqrt n\in\mathbb R^n$, and
\[
    v_i=\frac{ne_i-\mathbf1}{\sqrt{n(n-1)}},
    \qquad D_i=I+ev_i^\top+v_ie^\top,
\]
where $e_i$ is the $i$th coordinate vector.
Then $\|v_i\|=1$, $v_i\perp e$, $\sum_iv_i=0$, and
$v_i^\top v_j=-1/(n-1)$ for $i\ne j$.
Moreover, $n^{-1}\sum_iD_i=I$ and $0\preceq D_i\preceq2I$.
For a symmetric matrix collection $N=(N_1,\ldots,N_n)$, define
\[
    \mathcal F_k(N)=\frac1{n!}\sum_{\sigma\in\mathcal S_n}N_{\sigma(1)}\cdots N_{\sigma(k)}
    \quad(0\leq k\leq n),\qquad \mathcal F_0(N)=I.
\]
Then $\mathcal F_k(D)e=\lambda_ke$, where
\[
    \lambda_k=\left(1+\frac1{n-1}\right)^{k/2}
    \cos\left(k\arcsin\frac1{\sqrt n}\right)
    =\operatorname{Re}\left(1+\frac{\mathrm{i}}{\sqrt{n-1}}\right)^k.
\]
In the notation of the source, $v_i=\sqrt n\,y_i$.
The real-part formula follows from $\arctan(1/\sqrt{n-1})=\arcsin(1/\sqrt n)$.
\end{lemma}

\begin{lemma}[\cite{de2020random}]\label{sup:binomial}
Let $N_1,\ldots,N_n\in\mathbb R^{d\times d}$ be symmetric and let $a,b\in\mathbb R$.
For $0\leq k\leq n$, the averaged products in Lemma~\ref{sup:desa} satisfy
\[
    \mathcal F_k(aI+bN_1,\ldots,aI+bN_n)
    =\sum_{j=0}^k\binom kj a^{k-j}b^j\mathcal F_j(N_1,\ldots,N_n).
\]
\end{lemma}

\begin{lemma}\label{sup:energy}
Let $\mathcal V$ be a complex Hilbert space and let $S=S^*\preceq0$ be bounded.
For $f\in L^2([0,1];\mathcal V)$, write
$\|f\|_L^2=\int_0^1\|f(t)\|_{\mathcal V}^2\,dt$ and set
$y(t)=(\mathcal Kf)(t)=\int_0^t e^{(t-s)S}f(s)\,ds$.
\begin{enumerate}
\renewcommand{\labelenumi}{(\roman{enumi})}
\setlength{\itemsep}{2pt}
\item We have $\|e^{tS}\|\leq1$ for $t\geq0$ and $\|\mathcal Kf\|_L\leq\|f\|_L$.
\item The energy identity is
\[
    \int_0^1\|(-S)^{1/2}y(t)\|_{\mathcal V}^2\,dt+\tfrac12\|y(1)\|_{\mathcal V}^2
    =\operatorname{Re}\int_0^1\langle y(t),f(t)\rangle_{\mathcal V}\,dt
    \leq\|f\|_L^2.
\]
\item If $\mathcal V=\mathbb C^d$, $W=W^*$, and $u(t)=e^{t(S+\mathrm{i}W)}v$, then
\[
    \|v\|^2-\operatorname{Re}\langle v,u(1)\rangle
    =\int_0^1\|(-S)^{1/2}u(t)\|^2\,dt+\tfrac12\|u(1)-v\|^2.
\]
\end{enumerate}
\end{lemma}
\begin{proof}
The spectral theorem gives $\|e^{tS}\|\leq1$.
Cauchy--Schwarz gives $\|y(t)\|^2\leq t\int_0^t\|f(s)\|^2\,ds$;
integrating proves (i).
Taking real inner products of $y'=Sy+f$ with $y$ and integrating gives
the identity in (ii), since $y(0)=0$. Its upper bound follows from (i)
and Cauchy--Schwarz.
For (iii), $u'=(S+\mathrm{i}W)u$ gives
$\frac{d}{dt}\|u(t)\|^2=-2\|(-S)^{1/2}u(t)\|^2$.
Integrating and expanding $\|u(1)-v\|^2$ gives the result.
\end{proof}

\begin{lemma}\label{sup:endpoint}
Let $X,Y\in\mathbb R^{d\times d}$ be symmetric, $M\in\mathbb R^{d\times d}$,
and $a,b\in\mathbb R^d$. Then
\[
    |a^\top XMYb|\leq\|M\|\,\|Xa\|\,\|Yb\|.
\]
For $m\geq2$, if $M$ is a product of $m-2$ matrices of norm at most $\delta$ and any
number of contractions, this is at most $\delta^{m-2}\|Xa\|\,\|Yb\|$.
\end{lemma}
\begin{proof}
Apply Cauchy--Schwarz to $(Xa)^\top M(Yb)$ and use submultiplicativity.
\end{proof}

\section{Details of Experiments}

We consider the finite-sum quadratic objective
$f(x)=n^{-1}\sum_{i=1}^n f_i(x)$ on $\mathbb R^n$, where
$f_i(x)=\frac12 x^\top H_i x$.
Building on the simplex construction of \cite{de2020random}, let $e=\mathbf 1/\sqrt n$ and
$v_i=(ne_i-\mathbf 1)/\sqrt{n(n-1)}$, where $e_i$ is the $i$th standard basis vector, and define
\[
  H_i=\rho I+\bigl(\tfrac12-\rho\bigr)
      \bigl(ee^\top+v_iv_i^\top\bigr)
      -\tfrac12\bigl(ev_i^\top+v_ie^\top\bigr),
  \qquad \rho=0.05.
\]
Each $H_i$ has eigenvalues $0$, $1$, and $\rho$, with $\rho$ having multiplicity $n-2$. Thus every component is convex and $1$-smooth, and all components share the minimizer $x^\star=0$, with $f^\star=0$. The component Hessians are noncommuting, while their average is
\[
  \overline H=\tfrac12ee^\top+\mu(I-ee^\top),
  \qquad
  \mu=\rho+\frac{\tfrac12-\rho}{n-1}.
\]
Consequently, $f$ is strongly convex with condition number
$(2\mu)^{-1}<10$ for all values of $n$ considered.
Both methods start from $x_0=e$ and use
$x_{t+1}=x_t-\alpha\nabla f_{i_t}(x_t)$ without iterate averaging. SGD samples each index independently and uniformly with replacement. RR uses a uniformly random permutation. We run both methods for $n$ component-gradient evaluations.
The step size is constant within each run and takes the form
$\alpha=0.9\,n^{-p}$, with $p\in[0.2,1]$ and
$n\in\{10^2,10^3,10^4,10^5,10^6\}$.
For each $n$, we use the same objective, initialization, and budget
for every $p$. All tested step sizes satisfy $\alpha<1$, so each
update matrix $I-\alpha H_i$ has its spectrum in $[1-\alpha,1]$.
We compare the expected losses through
\[
  \frac{\mathbb E[f(x_n^{\mathrm{RR}})-f^\star]}
       {\mathbb E[f(x_n^{\mathrm{SGD}})-f^\star]},
\]
where the expectation is over the sampled indices.
This experiment measures expected loss on a prescribed family of instances, whereas Theorem~\ref{thm:obstruction} concerns a worst-case comparison of expected iteration operators.

\end{document}